\documentclass[sigconf]{acmart}

\usepackage{algorithm}
\usepackage{algorithmicx}
\usepackage{algpseudocode}
\usepackage{cleveref}

\usepackage{utfsym}

\usepackage{graphicx}   
\usepackage{booktabs}  
\usepackage{array}     
\usepackage{multirow}   
\usepackage{threeparttable}
\AtBeginDocument{%
  }

\setcopyright{acmlicensed}

\copyrightyear{2027}
\acmYear{2027}
\setcopyright{cc}
\setcctype{by}
\acmConference[KDD '27]{Proceedings of the 33rd ACM SIGKDD Conference on Knowledge Discovery and Data Mining V.1}{August 01--05, 2027}{San Jose, CA, USA}
\acmBooktitle{Proceedings of the 33rd ACM SIGKDD Conference on Knowledge Discovery and Data Mining V.1 (KDD '27), August 01--05, 2027, San Jose, CA, USA}
\acmDOI{10.1145/3862868.3871225}
\acmISBN{979-8-4007-3134-1/2027/08}

\begin{document}

\title{Uncertainty-Aware Reward Modeling for Partial Label Disambiguation}

%
\author{Jinfu Fan}
\orcid{0009-0001-7892-1315}
\affiliation{%
	\institution{Qingdao University}
	\city{Qingdao}
	\state{Shandong}
	\country{China}}
\email{fan\_jinfu@163.com}

\author{Xiaowen Yan}
\orcid{0009-0002-1389-5029}
\affiliation{%
	\institution{Qingdao University}
	\city{Qingdao}
	\state{Shandong}
	\country{China}}
\email{2019203437@qdu.edu.cn}

\author{Jiangnan Li}
\orcid{0009-0009-3216-3174}
\affiliation{%
	\institution{Qingdao University}
	\city{Qingdao}
	\state{Shandong}
	\country{China}}
\email{lijiangnan@qdu.edu.cn}

\author{Xiaohui Zhong}
\orcid{0009-0008-5975-1964}
\affiliation{%
	\institution{Qingdao University}
	\city{Qingdao}
	\state{Shandong}
	\country{China}}
\email{zhongxiaohui@qdu.edu.cn}

\author{Xueping Chen}
\orcid{0009-0007-9923-6230}
\affiliation{%
	\institution{Qingdao University}
	\city{Qingdao}
	\state{Shandong}
	\country{China}}
\email{2025021131@qdu.edu.cn}

\author{Ziyi Liu}
\orcid{0009-0008-1249-282X}
\affiliation{%
	\institution{Qingdao University}
	\city{Qingdao}
	\state{Shandong}
	\country{China}}
\email{2025021239@qdu.edu.cn}

\author{Linqing Huang}
\orcid{0000-0001-6892-8006}
\affiliation{%
	\institution{Shanghai Jiao Tong University}
	\city{Shanghai}
	\country{China}}
\email{huanglinqing@sjtu.edu.cn}

\author{Min Gan}
\authornote{The corresponding author.}
\orcid{0000-0002-2756-0054}
\affiliation{%
	\institution{Xiangjiang Laboratory}
	\city{Changsha}
	\state{Hunan}
	\country{China}}
\affiliation{%
	\institution{Qingdao University}
	\city{Qingdao}
	\state{Shandong}
	\country{China}}
\email{aganmin@aliyun.com}

\renewcommand{\shortauthors}{Jinfu Fan et al.}

\begin{abstract}
	
	
	\emph{Partial Label Learning} (PLL) addresses the challenging scenario where each training instance is associated with a set of candidate labels, among which only one is correct. Existing methods typically rely on heuristic disambiguation strategies or iterative label refinement, which  are prone to error accumulation and often lack reliable uncertainty estimation. To address these limitations, we propose a novel \emph{uncertainty-aware reward modeling for partial label disambiguation} (UA-PLL), which formulates label selection as a single-step decision-making problem under uncertainty. Specifically, we model the classifier as a Dirichlet-based policy network, enabling principled uncertainty quantification via evidential deep learning. Instead of performing deterministic label disambiguation, our method leverages an Actor–Critic architecture to adaptively select candidate labels for high-uncertainty instances through stochastic policies, thereby mitigating error propagation. To further guide the learning process, we design a unified reward mechanism that combines \emph{belief evolution}, capturing information gains during prediction updates, and \emph{ preference-aware evidence}, which enforces consistency with partial label constraints while penalizing conflicting predictions. Furthermore, we introduce a KNN-based label refinement module that maximizes mutual information to exploit semantic correlations among instances, enhancing local structural consistency and improving robustness to noisy candidate labels. Finally, we provide theoretical analysis on convergence and bias reduction, and extensive experiments demonstrate the effectiveness and robustness of UA-PLL across diverse PLL scenarios.

\end{abstract}



%

%

\maketitle

\section{Introduction}

Learning under imperfect supervision has become increasingly important, as large-scale annotated datasets remain costly and often difficult to obtain. Among various weakly supervised paradigms, \emph{partial label learning} (PLL) ~\cite{cour2011learning,wang2022partial} considers a realistic yet challenging scenario where each training instance is associated with a set of candidate labels, among which exactly one is the ground-truth label. This setting arises naturally in many real-world applications, such as crowdsourced annotation, web data mining, and medical diagnosis, where obtaining precise ground-truth labels is costly or infeasible. Although PLL can significantly reduce annotation cost, accurately identifying ground-truth labels from candidate label sets to reduce the impact of ambiguous labels poses a fundamental challenge to model training.

The core challenge of PLL lies in identifying the ground-truth label from the candidate set. To address this problem, existing approaches generally follow two strategies, i.e., \emph{non-deep disambiguation strategies} (NDS) \cite{berg2004s,luo2010learning,chai2019large,fuchs2024partial} and \emph{deep disambiguation strategies} (DDS) \cite{yao2020deep,fan2026evidential,fan2021partial,fan2026diffusion}. These methods typically rely on iterative refinement or confidence-based reweighting. Specifically, NDS approaches often adopt average-based disambiguation or maximum likelihood estimation, while DDS methods leverage self-training to progressively sharpen label distributions. Despite their empirical success, these approaches share a common limitation in that they treat disambiguation as a static estimation problem, where disambiguation labels are updated deterministically based on current predictions. Therefore, this paradigm inevitably leads to \textbf{\emph{error accumulation}}. Once incorrect labels are assigned high confidence, they are repeatedly reinforced during subsequent updates, resulting in confirmation bias and degraded generalization performance. This issue becomes particularly severe in highly ambiguous scenarios, where candidate sets are large and misleading labels are prevalent.


To address these issues, we revisit PLL from a fundamentally different perspective. Instead of treating label disambiguation as a static inference problem, we formulate it as a decision-making process under uncertainty. This perspective naturally connects PLL with {\em Reinforcement Learning} (RL) \cite{kaelbling1996reinforcement,fanmutual}, where the model learns to select labels through trial and error, guided by reward signals. RL offers a principled foundation for this setting. First, it naturally accommodates delayed supervision, where feedback is only available indirectly through accumulated rewards. Second, it enables an explicit trade-off between exploration and exploitation,  which is crucial for avoiding premature commitment to incorrect labels. Third, RL is well-suited for non-stationary targets, as pseudo-label distributions evolve during training. Finally, by optimizing rewards, RL captures the global impact of label decisions rather than relying on myopic updates. \emph{However, directly applying RL to PLL remains challenging, as it requires reliable uncertainty modeling and carefully designed reward functions}.

To address the above limitations, we propose a novel \emph{uncertainty-aware reward modeling for partial label disambiguation} (UA-PLL), which formulates the disambiguation process as a reinforcement learning problem in a {\em Markov Decision Process} (MDP) \cite{sutton1998reinforcement}. Our key idea is to integrate {\em evidential deep learning} (EDL) \cite{sensoy2018evidential} with Actor–Critic reinforcement learning, enabling both uncertainty-aware decision-making and adaptive label selection. Specifically, the model predictions as a Dirichlet distribution, whose parameters represent the amount of evidence supporting each class. This formulation allows us to explicitly capture epistemic uncertainty, which plays a crucial role in guiding exploration and exploitation. Based on this, we have designed an uncertainty-aware strategy that explores candidate labels when the uncertainty is high. Otherwise, it will rely on confident predictions. To guide policy optimization, we introduce a unified reward function consisting of two components. The first is a belief evolution reward, which measures information gain through changes in predictive distributions and encourages consistent updates. The second is a preference-aware evidential reward, which enforces the partial label constraint by rewarding actions within the candidate set and penalizing those outside it. Together, these reward signals provide both theoretical grounding and practical effectiveness. Furthermore, we introduce an additional innovative KNN-based label refinement module that maximizes {\em mutual information} (MI) to explore potential semantic correlations among instances. This module not only enhances the local structural consistency of the model but also effectively mitigates the adverse impact of noisy candidate labels, further distinguishing our approach from existing methods that lack explicit noise robustness mechanisms. Meanwhile, we provide theoretical analysis on convergence and bias reduction, and extensive experiments demonstrate the effectiveness and robustness of the proposed UA-PLL framework across various PLL scenarios. The contributions of this work are summarized as follows:

\begin{itemize}  
	\item We propose a novel perspective that formulates PLL as an uncertainty-aware decision-making problem and develop an evidential Actor–Critic framework that learns a Dirichlet-based policy with principled uncertainty estimation.

	\item  We introduce a theoretically grounded uncertainty-aware reward function that integrates belief evolution reward (information gain) and preference-aware evidential reward (constraint enforcement), providing principled supervision for policy optimization.
	

	\item 
	We propose an MI-guided label refinement strategy that leverages stochastic policies to adaptively select candidate labels under high uncertainty, enabling a principled trade-off between uncertainty modeling and bias mitigation in label correction.

\end{itemize}

\begin{figure*}[t] 
	\centering
	\includegraphics[scale=0.11]{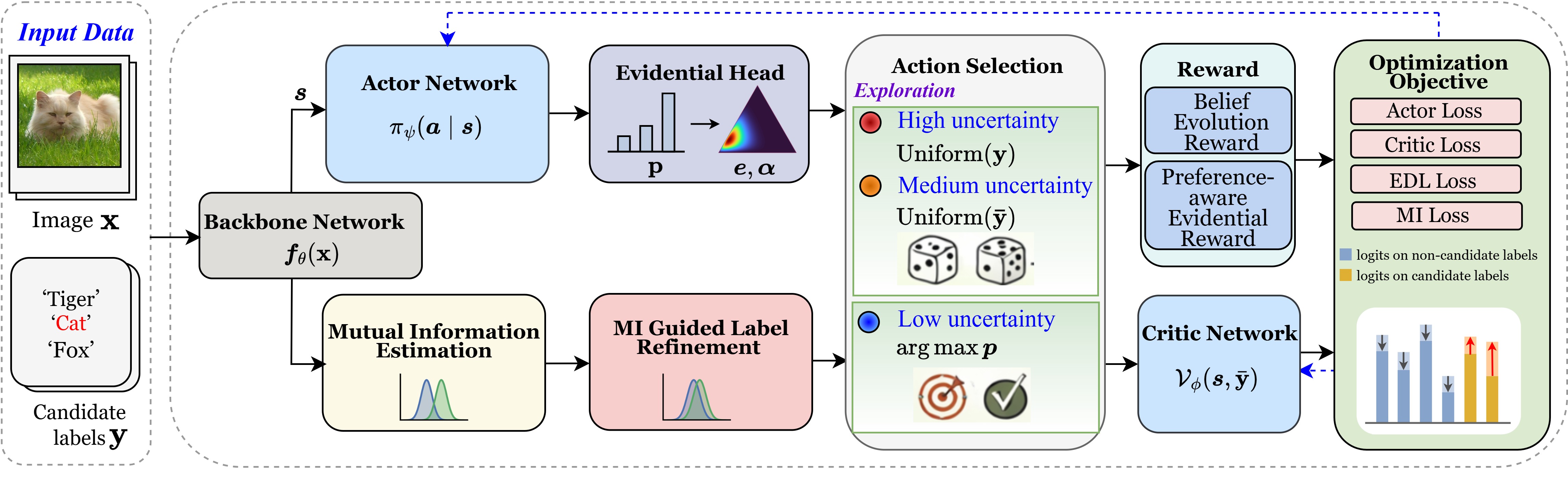}
	\caption{The framework of UA-PLL.}
	\label{fig1}
\end{figure*}

\section{Related Work}    

\subsection{Partial Label Learning} \label{2.1}

To alleviate the impact of ambiguous labels on classifier learning, two general strategies have been proposed for PLL, namely \emph{non-deep disambiguation strategies} (NDS) and \emph{deep disambiguation strategies} (DDS). NDS is based on the assumption that similar instances are likely to share the same label, and resolves ambiguity by exploiting relationships among candidate labels of neighboring instances \cite{chai2019large}. A variety of classical machine learning techniques have been applied within this framework, including \emph{$K$-Nearest Neighbors} (KNN) \cite{luo2010learning,zhang2016partial}, \emph{Expectation Maximization} (EM) \cite{liu2012conditional}, \emph{Low-Rank Representation} (LRR) \cite{fan2022addressing,chen2013dictionary}, and \emph{Support Vector Machines} (SVM) \cite{chai2019large,fan2023multi}. With the rapid advancement of deep neural networks, DDS has emerged as a dominant paradigm for PLL. These methods typically incorporate training objectives compatible with stochastic optimization to identify the true label from candidate sets. Representative approaches include introducing regularization terms \cite{wang2023pico+,feng2025partialA}, leveraging data augmentation \cite{chai2019large}, and reweighting loss functions \cite{wen2021leveraged,fan2021partial} to handle label ambiguity. More recently, instance-dependent PLL has been proposed to model more realistic ambiguous supervision scenarios. To address this setting, a range of approaches have been developed, including contrastive learning, Bayesian modeling, and variational inference \cite{xu2021instance,tang2024multi,tang2026calibratable}.


A key limitation of existing PLL methods lies in their reliance on static disambiguation heuristics, which are susceptible to error propagation, especially under high label ambiguity. In practice, label disambiguation is inherently a dynamic process, where early decisions influence feature representations and subsequently constrain future label predictions. This feedback loop can lead to a compounding effect, in which initial misassignments are progressively reinforced, ultimately resulting in significant and often irreversible degradation in performance.

\subsection{Reinforcement Learning}


\emph{Reinforcement learning} (RL) is a learning framework in which an agent learns decision-making policies through interactions with an environment, aiming to optimize long-term cumulative rewards \cite{sutton1998reinforcement}. A key advantage of RL lies in its ability to balance exploration and exploitation \cite{amin2021survey}, as well as its capability to handle delayed and sequential feedback \cite{xu2023optimizing}. These properties have enabled RL to be widely applied in complex real-world scenarios, particularly in robotics-related tasks \cite{kober2013reinforcement}. Preference-based reinforcement learning extends this framework by allowing agents to learn from relative preference feedback over trajectory segments, reducing the reliance on explicitly defined reward functions \cite{christiano2017deep}. More recently, PbRL has achieved notable success in fine-tuning large language models \cite{ouyang2022training}, where human preferences serve as scalable and flexible supervisory signals. Compared with supervised learning, RL provides a more suitable paradigm for scenarios with limited or unavailable explicit labels, as it enables agents to learn optimal behaviors through trial-and-error interactions guided by reward signals.

\section{UA-PLL Method}

We propose a novel uncertainty-guided RL approach for partial label disambiguation, formulating PLL as action execution in an MDP where an agent dynamically selects disambiguated labels based on their estimated credibility. Designing an appropriate reward function is crucial for building RL models in real-world applications, particularly when PLL labels are ambiguous. \emph{However, it is challenging to construct a reward function that yields trustworthy feedback under such ambiguity, as the reward model may receive ambiguous signals from candidate labels, potentially introducing bias into the classification model}. To address this issue, we propose a unified reward mechanism that combines belief evolution and preference-aware evidence to guide the action disambiguation labels process. Meanwhile, an MI guided label refinement propagation mechanism is employed to train the disambiguation strategy. The overall framework is shown in \Cref{fig1}, with detailed components introduced in subsequent subsections.

\subsection{Problem Formulation}

The PLL training dataset $\mathcal{D}=\left\{ (\mathbf{x}_{i},S_{i}) |1\leq i\leq N \right\}$ of $N$ instances contains feature vectors $\mathbf{x}_{i}\in \mathcal{X}$ and a set of candidate labels $S_{i}\subseteq \mathcal{Y}$. $\mathcal{Y}=\left\{  y_{c}:c=1,\ldots,Q \right\}$ denote the output space with $Q$ class labels and $\mathcal{X} = \mathbb{R}^{d}$ denote a $d$-dimensional feature space.  Particularly, instance $\mathbf{x}_{i}$ is annotated by a label vector $\mathbf{y}_{i}=\left\{ y_{c} \right\}^{Q}_{c=1}$, where $y_{ic} \in\{0,1\}$ denotes whether the label $y_{c}$ is present in the candidate labels (`1') or the non-candidate labels (`0'). The objective is to remove the influence of false-positive labels and learn an effective prediction model.

The UA-PLL problem is modeled as an MDP defined by $(\mathcal{S}, \mathcal{A}, \mathcal{\pi}, \mathcal{R})$, where $\mathcal{S}$ denotes the state space, $\mathcal{A}$ represents the action space, and $\mathcal{R}$ is a reward function. The objective of the RL agent is to learn a policy $\mathcal{\pi}$ that maximizes the expected cumulative reward. The latent label distribution is progressively refined through multiple policy interactions during training. We therefore model the disambiguation process as an episodic MDP, where each episode corresponds to a curriculum refinement trajectory.




\subsection{UA-PLL Framework}

UA-PLL adopts an actor-critic framework to learn the policy function by maximizing the expected cumulative reward. In this framework, the policy function $\mathcal{\pi}_{\psi}$ is considered as an $actor$, where policy network is parameterized by $\psi$ and outputs the probability  $\mathcal{\pi}_{\psi}(\boldsymbol{a}\mid \boldsymbol{s})$ for each action
condition on the current state, where $\boldsymbol{s} \in \mathcal{S}$ and $\boldsymbol{a} \in \mathcal{A}$. The value function $\mathcal{V}_{\phi}$ is introduced as a $critic$ to directly estimate the Q-value, which is parameterized by $\phi$.

\subsubsection{State Representation}

For each instance $\mathbf{x}_{i}$, the encoder $\mathbf{s}_i=\boldsymbol{f}_{\theta}(\mathbf{x}_{i})$ extracts discriminative features from input instances, where $\boldsymbol{f}_{\theta}$ is the backbone network with parameters $\theta$. As the state information, $\boldsymbol{s}_{i} $ provides potential information for instances and further captures discriminative feature representations through mutual information optimization, which is critical for reliable policy learning to select actions.

\subsubsection{Evidential Actor Network}

Our actor network outputs the probability $\mathcal{\pi}_{\psi}(\boldsymbol{a}_{i}\mid \boldsymbol{s}_{i})$ of each action condition in the current state. To capture the uncertainty of classification, we design and train a neural network to output the Dirichlet distribution $\mathrm{Dir}(\boldsymbol{p}_{i}|\boldsymbol{\alpha}_{i}) $ representing their multinomial opinion for instance $\mathbf{x}_{i}$, where $\boldsymbol{p}_{i}$ is a simplex representing class assignment probabilities. The actor network consists of two fully connected layers that are activated through softplus to ensure positivity. Therefore, UA-PLL performs disambiguation label by estimating the evidence vector $\boldsymbol{e}_{i} = \mathcal{\pi}_{\psi}(\mathbf{s}_{i})$, where $\boldsymbol{e} \in \mathbb{R}^{Q}$. The Dirichlet distribution can be calculated by $\boldsymbol{\alpha}=\boldsymbol{1}+\boldsymbol{e}$. Then, the class probability can be computed as,
\begin{equation} \label{U1}
	\begin{aligned}
		p_{ic} = \frac{\alpha_{ic}}{\sum_j^{Q} \alpha_{ij}}, \quad
		u_i = \frac{Q}{\sum_j^{Q} \alpha_{ij}}, \quad
		b_{ic} = \frac{ \alpha_{ic}-1}{\sum_j^{Q} \alpha_{ij}}
	\end{aligned}
\end{equation}

\noindent where $p_{ic}$ is class probability. $u_i$ is uncertainty mass, it quantifies the epistemic uncertainty of the prediction for the instance $\mathbf{x}_{i}$. $b_{ic}$ is belief mass, which represents the direct evidence that the model assigns the $c$-th class for the $\mathbf{x}_{i}$.

\subsubsection{Critic Network} 

The critic network $\mathcal{V}_{\phi}(\boldsymbol{s}, \bar{\mathbf{y}})$ estimates the value function (expected cumulative reward) by taking as input the concatenation of the state representation $\boldsymbol{s}$ and the refined candidate label $\bar{\mathbf{y}}$. It is implemented as a two-layer fully connected network with ReLU activations. During optimization, the critic guides the actor by quantifying the quality of label selection decisions.

\subsection{MI Guided Evidential Disambiguation} 

\subsubsection{KNN-based Label Refinement} 

To mitigate label ambiguity in PLL, we propose a $K$-nearest neighbor attention module that aggregates information from the neighborhood to generate more reliable soft labels. Specifically, for each instance $\mathbf{x}_{i}$, we compute its $K$-nearest neighbors in the embedding space based on cosine similarity between features $\boldsymbol{s}_i$. The attention weight $w_{ij}$ is computed using similarities of instance pairs in the embedding space,
\begin{equation} \label{U2}
	\begin{aligned}
		w_{ij} = \frac{\exp(\text{sim}(\boldsymbol{s}_i, \boldsymbol{s}_j)/\tau)} {\sum_{l \in \mathcal{N}_k(\boldsymbol{s}_{i})} \exp(\text{sim}(\mathbf{z}_i, \boldsymbol{s}_l)/\tau)}
	\end{aligned}
\end{equation}

\noindent where $\mathcal{N}_k(\boldsymbol{s}_{i})$ denotes the KNN set of instance $\mathbf{x}_{i}$,  $\tau$ is a temperature hyperparameter, and $\text{sim}(\cdot,\cdot)$ denotes the cosine similarity. Then, the refined candidate label by aggregating neighbor labels can be calculated by,
\begin{equation} \label{U3}
	\begin{aligned}
		\bar{\mathbf{y}}_i = \text{norm}(\sum_{j \in \mathcal{N}_k(\mathbf{x}_{i})}\eta_{1} w_{ij} \mathbf{y}_{j} + \eta_{2}\mathbf{y}_{i} + \eta_{3}\boldsymbol{p}_{i})
	\end{aligned}
\end{equation}

\noindent where $\text{norm}(\cdot)$ is a normalization function. $\eta_{1}$, $\eta_{2}$ and $\eta_{3}$ are  the balance parameters, where $\eta \in (0,1)$.

\subsubsection{Mutual Information Loss} 

To enhance the distinguishability of features, we added an MI loss to better mine potential semantic correlations between instances. This not only enhances the local structural consistency of state representation, but also effectively mitigates the adverse effects of noisy candidate labels. To this end, we introduce MI between positive and negative feature representations as a principled confidence measure. Then, we use variational $f$-divergence estimation \cite{poole2019variational} to maximize MI, which can be calculated by, 
\begin{equation} \label{U4}
	\begin{aligned}
		\mathcal{L}_{\mathrm{MI}}
		= 1
		+ \mathbb{E}_{\mathbb{P}}\!\left[ V(\boldsymbol{s}_i, \boldsymbol{s}_i^{+}) \right]
		- \mathbb{E}_{\mathbb{Q}}\!\left[ \exp\!\left( V(\boldsymbol{s}_i, \boldsymbol{s}_i^{-}) \right) \right]
	\end{aligned}
\end{equation}

\noindent where $V(\cdot)$ denotes the density estimator, $\mathbb{P}$ represents the joint distribution, and $\mathbb{Q}$ denotes the product of marginal distributions. For each instance representation $\boldsymbol{s}_i$, we define $\boldsymbol{s}_i^{+}$ and $\boldsymbol{s}_i^{-}$ as its positive and negative counterparts, respectively. Specifically, $\boldsymbol{s}_i^{+}$ is selected from the $K$-nearest neighbors of $\boldsymbol{s}_i$, while $\boldsymbol{s}_i^{-}$ is sampled from instances whose candidate label sets have no overlap with that of $\boldsymbol{s}_i$. By maximizing MI, we encourage consistency between the joint distribution and the marginal distributions, thereby increasing the similarity between $\boldsymbol{s}_i$ and its positive samples while reducing similarity with negative samples. This process leads to more discriminative feature representations, which in turn improves the model's ability to resolve label ambiguity. In particular, the learned representation promotes intra-class compactness and inter-class separability, ultimately enhancing both discriminative power and generalization performance.

\subsection{Uncertainty-Aware Reward}  

\subsubsection{Uncertainty-aware Action Selection}  

Given state $\boldsymbol{s}_{i}$, we use the uncertainty estimation $u$ of label disambiguation to select potential ground-truth label of candidate labels to enhance the exploratory behavior of the learning process, the label distribution evolves as,
\begin{equation} \label{U5}
	\tilde { \mathbf{y} } _ { i }  = \begin{cases} 
		\arg \max \boldsymbol{p}_{i}, & u_{i} < \beta_{low} , \\ 
		\text{Uniform}(\bar{\mathbf{y}}_i)  , & \beta_{low} \leq u_{i} \leq  \beta_{high} , \\ 
		\text{Uniform}(\mathbf{y}_i) , & \beta_{high} < u_{i} , 
	\end{cases}
\end{equation}


\noindent where $\tilde { \mathbf{y} } _ { i }$ denotes the propagated disambiguated label, and $\beta_{\text{high}}$ and $\beta_{\text{low}}$ represent the upper and lower uncertainty thresholds, respectively. When the uncertainty $u$ exceeds $\beta_{\text{high}}$, the model exhibits low confidence in its current prediction, indicating a high risk of incorrect disambiguation. In this case, we adopt a uniform sampling strategy over the candidate label set to encourage exploration. Conversely, when $u$ falls below $\beta_{\text{low}}$, the model is confident in its prediction, and we select the label with the highest probability from the actor output to exploit reliable decisions. For intermediate uncertainty levels, labels are sampled from a categorical distribution parameterized by the refined label distribution $\bar{\mathbf{y}}$.

This uncertainty-aware decision mechanism effectively balances exploration and exploitation during label disambiguation. By adaptively adjusting the action selection strategy based on uncertainty, the model explores a broader state–action space, mitigates the risk of suboptimal solutions, and improves robustness under noisy supervision.

\subsubsection{Reward Mechanism} In RL, the reward function evaluates the quality of actions taken in a given state $\boldsymbol{s}$ and guides the learning process toward the desired objective. To achieve the goal of eliminating the ambiguous labels in the proposed UA-PLL framework, we design a reward function tailored for PLL. It approximates the potential true reward by incorporating a belief evolution reward and a preference-aware evidential reward, thereby enabling effective label disambiguation.

{\em 1) \textbf{Belief Evolution Reward}:} Measure the KL divergence change of the current prediction relative to the previous moment, and combine it with belief gain and conflict penalty,
\begin{equation} \label{U6}
	\mathcal{R}_{1} = -\mathrm{KL}\bigl(p_i^{(t)} \| p_i^{(t-1)}\bigr) + \gamma_{1} \cdot \sum_{c \in  S_{i}}  \bigl(b_{ic}^{(t)} - b_{ic}^{(t-1)}\bigr) - \gamma_{2} \cdot (1 - \sum_c p_{ic} y_{ic})
\end{equation}


\noindent where $b_{ic}$ denotes the belief mass, and $1 - \sum_c p_{ic} y_{ic}$ represents the candidate conflict degree. $\gamma_{1}$ and $\gamma_{2}$ are balance parameters. $t$ is the number of iterations. The reward function comprises three complementary components. The first term is the KL divergence, which primarily limits the magnitude of updates to prevent policy collapse. The second term focuses on candidate preference, encouraging the transfer of probability mass toward candidate labels. The third term penalizes non-candidate labels to suppress incorrect assignments. Together, these components form a structured, preference-driven optimization objective. Meanwhile, the evidence beliefs further regulate the reliability of the reward signal, guiding the model to progressively concentrate predictions within the candidate set, thereby enabling stable and robust learning under ambiguous supervision.

{\em 2) \textbf{Preference-aware Evidential Reward}:} Intuitively, the preference of disambiguation labels within candidate labels is greater than that of non-candidate labels $(y_{j} \in S_i)\succ(y_{l} \not\in S_i)$. Therefore, we define a preference-aware evidential reward to guide the agent in selecting appropriate labels under ambiguous supervision. The reward function is formulated as,
\begin{equation} \label{U7}
	\mathcal{R}_{2} = \frac{(2 \cdot I[\tilde { \mathbf{y} } _ { i } \in S_i] - 1) \cdot p_{i,\tilde { \mathbf{y} } _ { i }}}{u_i}
\end{equation}

\noindent where $I[\cdot]$ is the indicator function (reward +1 for candidate labels, -1 otherwise), scaled by prediction confidence and inverse uncertainty. In this formulation, candidate labels are the only possible source of correct disambiguation, while non-candidate labels are always incorrect. By contrasting positive and negative rewards, the reinforcement learning algorithm is encouraged to favor candidate labels and suppress the selection of non-candidate ones. Meanwhile, the predictive confidence of the model is incorporated as an adaptive weighting mechanism, amplifying rewards for high-confidence predictions. Furthermore, the influence of ambiguous instances is reduced by leveraging uncertainty estimates. Within such a RL framework, the reward function enables the agent to learn through trial and error, automatically identifying the correct label from the candidate set while adjusting the learning pace based on uncertainty. This design leads to improved performance in PLL tasks.

Therefore, we design an uncertainty-aware reward function combining evidential belief gain and candidate preference,
\begin{equation} \label{U8}
	\mathcal{R} = \mathcal{R}_{1} + \mathcal{R}_{2}
\end{equation}

The design of this reward is equivalent to maximizing the constrained information gain, and the theoretical analysis of the reward is provided in \textbf{Appendix A.1}.





\subsection{UA-PLL Optimization Objective}

{\em Advantage Estimation:} The advantage function is defined as $A_{i}=\mathcal{R}_{i} - \mathcal{V}_{\phi}(\boldsymbol{s}_{i}, \bar{\mathbf{y}}_i)$, computed as the difference between the received reward $\mathcal{R}_{i}$ and the estimated state value $\mathcal{V}_{\phi}(\boldsymbol{s}_{i}, \bar{\mathbf{y}}_i)$, which is normalized to stabilize training.

{\em 1) Actor Loss:} The actor loss adopts the policy gradient formulation to guide the agent toward selecting appropriate labels,
\begin{equation} \label{U9}
	\mathcal{L}_{\text{actor}} = -\mathbb{E}\left[A_i \log \mathcal{\pi}_{\psi}(\boldsymbol{a}_{i}\mid \boldsymbol{s}_{i})\right]
\end{equation}

This term encourages actions with positive advantage and discourages those with negative advantage.

{\em 2) Critic Loss:} The critic network is trained to minimize the mean squared error between its value estimate and the observed reward,
\begin{equation} \label{U10}
	\mathcal{L}_{\text{critic}} = \left\| \mathcal{V}_{\phi}(\boldsymbol{s}_{i}, \bar{\mathbf{y}}_i) - \mathcal{R}_{i} \right\|^2
\end{equation}

This provides a stable baseline for advantage estimation, reducing variance in policy updates.

{\em 3) Evidential Loss:} To model predictive uncertainty, we employ an EDL loss based on the Dirichlet distribution,
\begin{equation} \label{U11}
	\mathcal{L}_{\text{EDL}} = \sum_c^{Q} \bar{y}_{ic} \bigl( \psi(K_i) - \psi( \alpha_{ic}) \bigr)
\end{equation}

\noindent where $\alpha_{ic}$ denotes the Dirichlet parameters (evidence) for class $y_{c}$, and \(K_i = \sum_c \alpha_{ic}\) is the total evidence strength. $\psi(\cdot)$ represents digamma function. This formulation encourages the model to concentrate evidence on the correct class while enabling uncertainty quantification.

The overall training objective is composed of four complementary loss terms, each addressing a distinct aspect of learning under ambiguous supervision,
\begin{equation} \label{U12}
	\mathcal{L} = \mathcal{L}_{\text{actor}} + \mathcal{L}_{\text{critic}} + \mathcal{L}_{\text{EDL}} + \lambda_{MI}\mathcal{L}_{\text{MI}}
\end{equation}


\noindent where $\lambda_{MI}$ is balance parameter. The actor–critic pair enables the agent to learn a label selection policy through trial and error, guided by preference-aware rewards. The evidential loss provides reliable uncertainty estimates, which naturally modulate the magnitude of the reward signal. Meanwhile, the MI loss encourages a well-structured feature space, supporting more accurate and robust policy learning. Together, these components enable the model to progressively resolve label ambiguities, achieving stable and robust learning under partial supervision. The overall learning process of the proposed UA-PLL method is summarized in \Cref{alg:algorithm}.


\begin{algorithm}[t]
	\caption{UA-PLL Framework}
	\label{alg:algorithm}
	\begin{algorithmic}
		\State {\bfseries Input:}  Dataset $\mathcal{D}={(\mathbf{x}_{i},\mathbf{y}_{i})}$, the policy function $\mathcal{\pi}_{\psi}$, and the value function $\mathcal{V}_{\phi}(\boldsymbol{s})$ \\
		\textbf{Output}: $\mathbf{y}^{*}=\arg \max  (\boldsymbol{f}_{\theta}(\boldsymbol{g}_{\psi}(\mathbf{x})))$ 
		\State Initialization
		\While{$t < maxIter$}
    	\State Compute state representation according to $\mathbf{s}_i=\boldsymbol{f}_{\theta}(\mathbf{x}_{i})$;
    	\State Calculate uncertainty and belief according to Eq.($\ref{U1}$);
		\State MI guided label refinement according to Eq.($\ref{U3}$);
		\State Policy action: Sample action according to Eq.($\ref{U5}$);
		\State Reward computation according to Eq.($\ref{U8}$);
		\State Update actor-critic according to Eq.($\ref{U12}$);
		\EndWhile
	\end{algorithmic}
\end{algorithm}

\begin{table*}[t]
	\centering
	\caption{Accuracy comparisons on real-world partially labeled datasets.}
	\scalebox{0.9}{
		\begin{tabular}{c|cccccccc}
			\hline
			\hline\noalign{\smallskip}
			\multirow{2}{*}{Method} & \multicolumn{8}{c}{Datasets} \\  
			\cmidrule(lr){2-9}  
			& \textbf{UA-PLL}   & CC & PRODEN & LW & CAVL & DIRK & VALEN & PiCO\\
			\midrule
			\textbf{Lost}& \textbf{77.68 $\pm$ 0.23}\% & 69.29 $\pm$ 0.31\% & 65.17 $\pm$ 0.72\% & 67.11 $\pm$ 0.78\% & 63.11 $\pm$ 0.72\% & 74.26 $\pm$ 0.58\% &  71.56 $\pm$ 0.80\% &  65.33 $\pm$ 0.75\%  \\
			
			\textbf{MSRCv2} &\textbf{55.71 $\pm$ 0.45}\%  & 48.57 $\pm$ 0.29\% & 52.00 $\pm$ 0.46\% & 47.15 $\pm$ 0.75\% & 52.84 $\pm$ 0.16\% & 44.61 $\pm$ 0.32\% & 45.89 $\pm$ 0.55\%& 49.14 $\pm$ 0.57\%                   \\
			
			\textbf{Birdsong}& \textbf{73.95 $\pm$ 0.32}\% & 56.31 $\pm$ 0.81\% & 63.38 $\pm$ 0.52\% & 66.50 $\pm$ 0.73\% & 70.50 $\pm$ 0.92\% & 71.28 $\pm$ 0.21\% & 72.30 $\pm$ 0.49\% & 61.29 $\pm$ 0.21\%             \\
			
			\textbf{Soccer Player} &\textbf{57.20 $\pm$ 0.39}\% & 49.12 $\pm$ 0.34\% & 51.45 $\pm$ 0.19\% & 49.15 $\pm$ 0.38\% & 54.27 $\pm$ 0.37\% & 53.37 $\pm$ 0.48\% & 53.91 $\pm$ 0.12\% &55.13 $\pm$ 0.48\%              \\
			
			\textbf{Yahoo!News} &64.12 $\pm$ 0.51\% & 52.47 $\pm$ 0.34\%  & 59.06 $\pm$ 0.38\%  & 47.03 $\pm$ 0.37\%  & 63.86 $\pm$ 0.58\% & 61.38 $\pm$ 0.22\%  & 67.73 $\pm$ 0.32\% & \textbf{68.71 $\pm$ 0.22}\%      \\
			
			\noalign{\smallskip}\hline
			\hline
	\end{tabular}}
	
	\label{T1}
\end{table*}

\begin{figure*}[h] 
	\centering
	\includegraphics[scale=0.075]{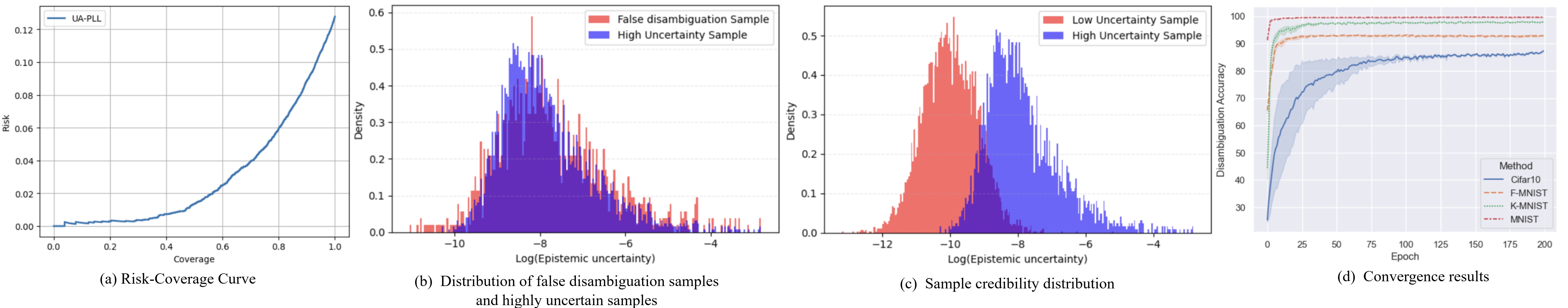}
	\caption{Analysis of the impact of UA-PLL on disambiguation accuracy.}
	\label{fig2}
\end{figure*}

\section{Experiments}
\subsection{Experimental Details}

\textbf{Datasets}. To evaluate the performance of the proposed UA-PLL algorithm, we perform experiments on four widely used benchmark datasets, including \textbf{MNIST} \cite{lecun1998gradient}, \textbf{Fashion-MNIST} \cite{xiao2017fashion}, \textbf{Kuzushiji-MNIST} \cite{clanuwat2018deep}, and \textbf{CIFAR-10} \cite{krizhevsky2009learning}. For these datasets, partial label annotations are generated synthetically following the standard protocol described in \cite{yao2021network}. Specifically, for each instance, the candidate label set is constructed by conducting $Q-1$ independent Bernoulli trials, where the parameter $q$ controls the probability of incorporating an incorrect label. A higher value of $q$ leads to candidate sets with greater label ambiguity, thereby increasing the difficulty of disambiguation. In our experiments, we evaluate the robustness of UA-PLL under varying levels of label noise by considering three noise rates, $q \in \left\{  0.1,0.3,0.5 \right\}$, across all four benchmark datasets. Beyond synthetic partial label settings, we also assess our method on five real-world partially labeled datasets, namely \textbf{Lost} \cite{cour2011learning}, \textbf{BirdSong} \cite{briggs2012rank}, \textbf{MSRCv2} \cite{liu2012conditional}, \textbf{Soccer Player} \cite{zeng2013learning}, and \textbf{Yahoo!News} \cite{guillaumin2010multiple}. These datasets naturally exhibit label ambiguity and thus provide a more realistic evaluation environment. Detailed dataset statistics and preprocessing steps are provided in \textbf{Appendix B.1}.

\textbf{Comparison Methods}. To thoroughly assess the performance advantages of the UA-PLL algorithm, we compare it against several state-of-the-art PLL methods, including CC \cite{feng2020provably}, PRODEN \cite{lv2020progressive}, LW \cite{wen2021leveraged}, CAVL \cite{zhang2021exploiting}, DIRK \cite{wu2024distilling}, VALEN \cite{xu2024variational}, and PiCO \cite{wang2023pico+}. For each competing method, hyperparameters are configured following the recommendations in the respective original papers, with detailed settings provided in \textbf{Appendix B.2}.

\textbf{Implementation Details}. The implementation is based on PyTorch \cite{paszke2019pytorch} training, and all experiments are conducted with an NVIDIA GeForce RTX 4090 GPU. The backbone network uses an MLP and ConvNet to apply to real-world partially labeled datasets and benchmark datasets, which outputs feature representations. The RL component is implemented using an Actor–Critic architecture, where both the actor and critic are parameterized by two-layer multilayer perceptrons with $ReLU$ activations. We train models for $200$ epochs, $512$ batch size and use the Adam optimizer with a momentum of $0.9$. Label refinement is performed using a $k$-nearest neighbor attention mechanism in the normalized feature space. The number of neighbors is fixed to $k=8$, and the temperature parameter is set to $\tau=0.5$. The balance parameters $\eta_{1}=0.3$, $\eta_{2}=0.5$, $\eta_{3}=0.2$. $\gamma_{1}$, $\gamma_{2}$, $\lambda_{MI}$, $\beta_{low}$ and $\beta_{high}$ are set to $0.5$, $0.3$, $0.2$, $0.3$ and $0.7$, respectively. The detailed parameter sensitivity analysis is shown in the \textbf{Appendix B.5}.

\subsection{Experimental Results}

\subsubsection{Comparisons with State-of-the-arts Methods}


As presented in \Cref{T1} and \Cref{T2}, we summarize the disambiguation accuracy of all evaluated methods on the real-world and synthetic benchmark datasets, respectively. Among the 35 experimental configurations (5 real-world datasets $\times$ 7 competing algorithms) reported in \Cref{T1}, UA-PLL achieves superior performance over all other methods in $94.3\%$ of the cases. Notably, on the \textbf{Soccer Player}, \textbf{BirdSong}, \textbf{MSRCv2}, and \textbf{Lost} datasets, UA-PLL consistently delivers the highest accuracy. Specifically, UA-PLL surpasses the best baseline method by average margins of $2.03\%$, $1.65\%$, $2.86\%$, $3.42\%$, respectively.
As shown in \Cref{T2}, when compared with loss function-based PLL algorithms, UA-PLL consistently outperforms PRODEN, LW, CC, and CAVL across the benchmark datasets. Even against more structurally sophisticated approaches such as VALEN, DIRK, and PiCO, UA-PLL still exhibits stronger disambiguation capability, particularly on the \textbf{MNIST}, \textbf{F-MNIST}, and \textbf{K-MNIST} datasets. We attribute this favorable performance to the uncertainty-guided RL disambiguation mechanism inherent to UA-PLL. This design adaptively modulates the confidence of soft label propagation according to the dependency among feature representations, and directs RL to explore promising disambiguation strategies based on the credibility of the disambiguation process, thereby progressively enhancing the label disambiguation ability of the model.

\begin{table*}	
	\centering	
	\caption{Comparative disambiguation accuracy (mean $\pm$ std) across datasets.}	
	\scalebox{0.9}
		{
			\begin{tabular}{cp{0.22cm}|cccccccc}		
				\hline		
				\hline\noalign{\smallskip}		
				\multirow{2}{*}{Dataset}&\multirow{2}{*}{$q$} & \multicolumn{8}{c}{Method} \\		
				\cmidrule(r){3-10} 	
				&	      &\textbf{UA-PLL} &  PRODEN &  LW   &   VALEN&   CC  &CAVL & DIRK  & PiCO    \\		

				\midrule
				
				&0.1                   &\textbf{99.64 $\pm$ 0.08}\%   &98.91 $\pm$ 0.03\%   & 98.76 $\pm$ 0.03\%   &98.75 $\pm$ 0.02\%    & 98.57 $\pm$ 0.38\%   &98.95 $\pm$ 0.04\%   &98.92 $\pm$ 0.25\%  &98.97 $\pm$ 0.12\%                                  \\
				\textbf{MNIST}&0.3     &\textbf{99.64 $\pm$ 0.13}\%   &98.71 $\pm$ 0.02\%   & 98.64 $\pm$ 0.02\%   &98.66 $\pm$ 0.03\%   & 98.28 $\pm$ 0.23\%   &98.90 $\pm$ 0.15\%   &98.54 $\pm$ 0.29\%  &98.85 $\pm$ 0.14\%                  \\
				& 0.5                  &\textbf{99.57 $\pm$ 0.07}\%   &98.67 $\pm$ 0.03\%   & 98.41 $\pm$ 0.03\%   &98.32 $\pm$ 0.02\%    & 97.86 $\pm$ 0.19\%   &98.71 $\pm$ 0.04\%   &98.31 $\pm$ 0.13\%  &98.63 $\pm$ 0.03\%                               \\
				\midrule
				
				&0.1                  &\textbf{93.96 $\pm$ 0.21}\%  &88.27 $\pm$ 0.03\%  & 88.18 $\pm$ 0.05\%  &90.72 $\pm$ 0.06\%    & 90.83 $\pm$ 0.17\%     &90.32 $\pm$ 0.08\%   &93.71 $\pm$ 0.10\%  &93.36 $\pm$ 0.09\%                                                \\
				\textbf{F-MNIST}&0.3  &\textbf{93.64 $\pm$ 0.19}\%  &87.83 $\pm$ 0.04\%  & 88.02 $\pm$ 0.04\%  &90.16 $\pm$ 0.06\%   & 89.92 $\pm$ 0.41\%     &89.77 $\pm$ 0.04\%   &92.10 $\pm$ 0.19\%  &93.12 $\pm$ 0.12\%                                  \\
				& 0.5                 &\textbf{93.48 $\pm$ 0.32}\%  &87.01 $\pm$ 0.03\%  & 87.66 $\pm$ 0.06\%  &89.51 $\pm$ 0.04\%   & 88.76 $\pm$ 0.16\%     &88.92 $\pm$ 0.11\%   &91.23 $\pm$ 0.24\%  &92.88 $\pm$ 0.03\%                                 \\
				\midrule
				
				&0.1                  &\textbf{98.35 $\pm$ 0.12}\% &91.11 $\pm$ 0.03\%  & 92.78 $\pm$ 0.04\%  &92.67 $\pm$ 0.06\%    &  92.52 $\pm$ 0.26\%    &93.73 $\pm$ 0.16\%   &97.13 $\pm$ 0.32\%  &97.68 $\pm$ 0.06\%                                        \\
				\textbf{K-MNIST}&0.3  &\textbf{98.32 $\pm$ 0.09}\% &90.67 $\pm$ 0.04\%  & 91.28 $\pm$ 0.03\%  &91.75 $\pm$ 0.22\%   &  91.17 $\pm$ 0.04\%    &93.57 $\pm$ 0.11\%    &96.49 $\pm$ 0.47\%  &97.34 $\pm$ 0.03\%                                   \\
				& 0.5                 &\textbf{98.15 $\pm$ 0.16}\% &89.00 $\pm$ 0.05\%  & 86.55 $\pm$ 0.06\%  &90.40 $\pm$ 0.03\%    &  89.44 $\pm$ 0.48\%    &91.57 $\pm$ 0.22\%  &96.13 $\pm$ 0.51\%  &97.15 $\pm$ 0.12\%                                    \\
								\midrule		
				&0.1                   &89.88 $\pm$ 0.34\%   &84.12 $\pm$ 0.36\%  & 81.43 $\pm$ 0.13\%  &83.21 $\pm$ 0.10\%  & 85.35 $\pm$ 0.19\%  &83.37 $\pm$ 0.07\%    &92.41 $\pm$ 0.23\%  &\textbf{92.67 $\pm$ 0.46}\%       \\
				\textbf{CIFAR-10}&0.3  &87.31 $\pm$ 0.45\%   &83.36 $\pm$ 0.46\%  & 80.95 $\pm$ 0.17\%  &82.87 $\pm$ 0.26\%   & 82.50 $\pm$ 0.24\%  &77.53 $\pm$ 0.34\%    &92.14 $\pm$ 0.12\%  &\textbf{92.29 $\pm$ 0.17}\%                           \\
				& 0.5                  &86.03 $\pm$ 0.27\%   &77.52 $\pm$ 0.18\%  & 78.72 $\pm$ 0.17\%  &81.88 $\pm$ 0.20\%  & 79.33 $\pm$ 0.41\%  &73.25 $\pm$ 0.17\%     &91.34 $\pm$ 0.14\%  &\textbf{91.35 $\pm$ 0.24}\%                                    \\

				\noalign{\smallskip}\hline
				\hline		
			\end{tabular}
		}
		
		\label{T2}
	\end{table*}

 \begin{figure*}[h] 
	\centering
	\includegraphics[scale=0.095]{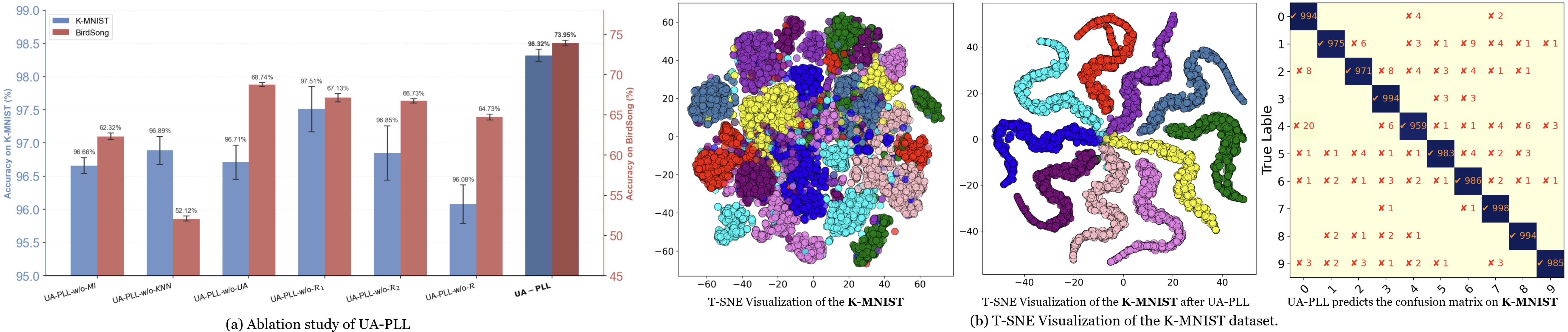}
	\caption{Validity verification of UA-PLL.}
	\label{fig3}
\end{figure*}

\subsubsection{Analysis of Ablation Studies} 

 
To thoroughly assess the individual contributions of each component within the proposed UA-PLL framework, we carry out extensive ablation experiments using the \textbf{K-MNIST} dataset (with a noise rate of $q=0.3$) and the \textbf{BirdSong} dataset. Specifically, we consider six ablated variants.
 UA-PLL-w/o-${MI}$, which excludes the MI term from the loss functions. UA-PLL-w/o-$KNN$ drops MI guided KNN-based label refinement. UA-PLL-w/o-$UA$, which discards uncertainty‑aware action selection and instead employs only random strategy functions to enhance the exploratory behavior of the learning process. UA-PLL-w/o-$\mathcal{R}_{1}$ drops the belief evolution reward, UA-PLL-w/o-$\mathcal{R}_{2}$ drops the preference-aware evidential reward, and UA-PLL-w/o-$\mathcal{R}$ drops the $\mathcal{R}_{1}$ and $\mathcal{R}_{2}$ and relies solely on the KL divergence.

\begin{figure*}[h] 
	\centering
	\includegraphics[scale=0.087]{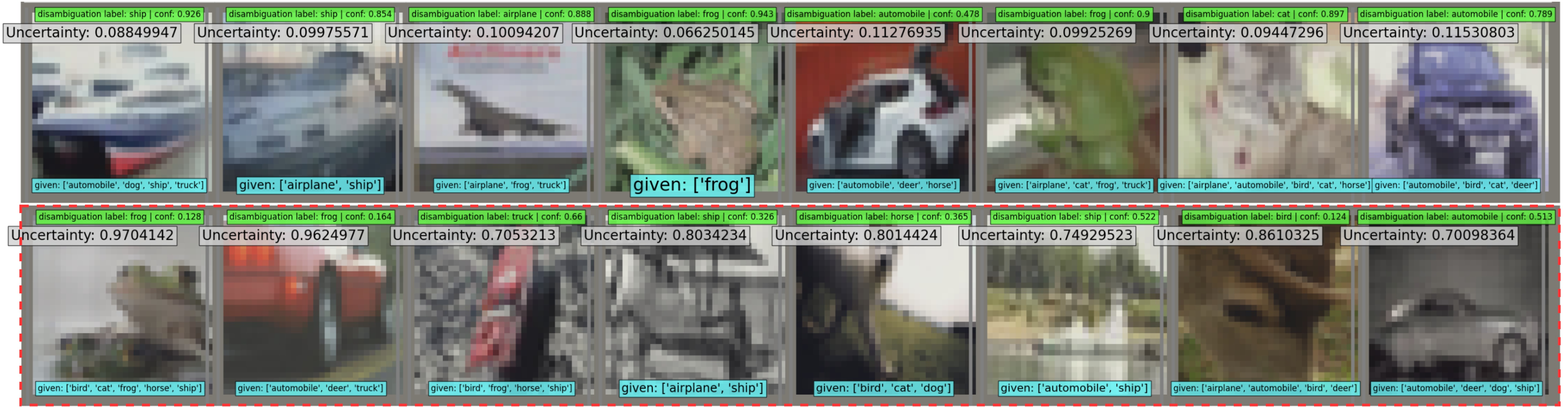}
	\caption{Visualization of disambiguation results of UA-PLL on \textbf{CIFAR-10} dataset.}
	\label{fig5}
\end{figure*}

\begin{figure}[h] 
	\centering
	\includegraphics[width=0.475\textwidth]{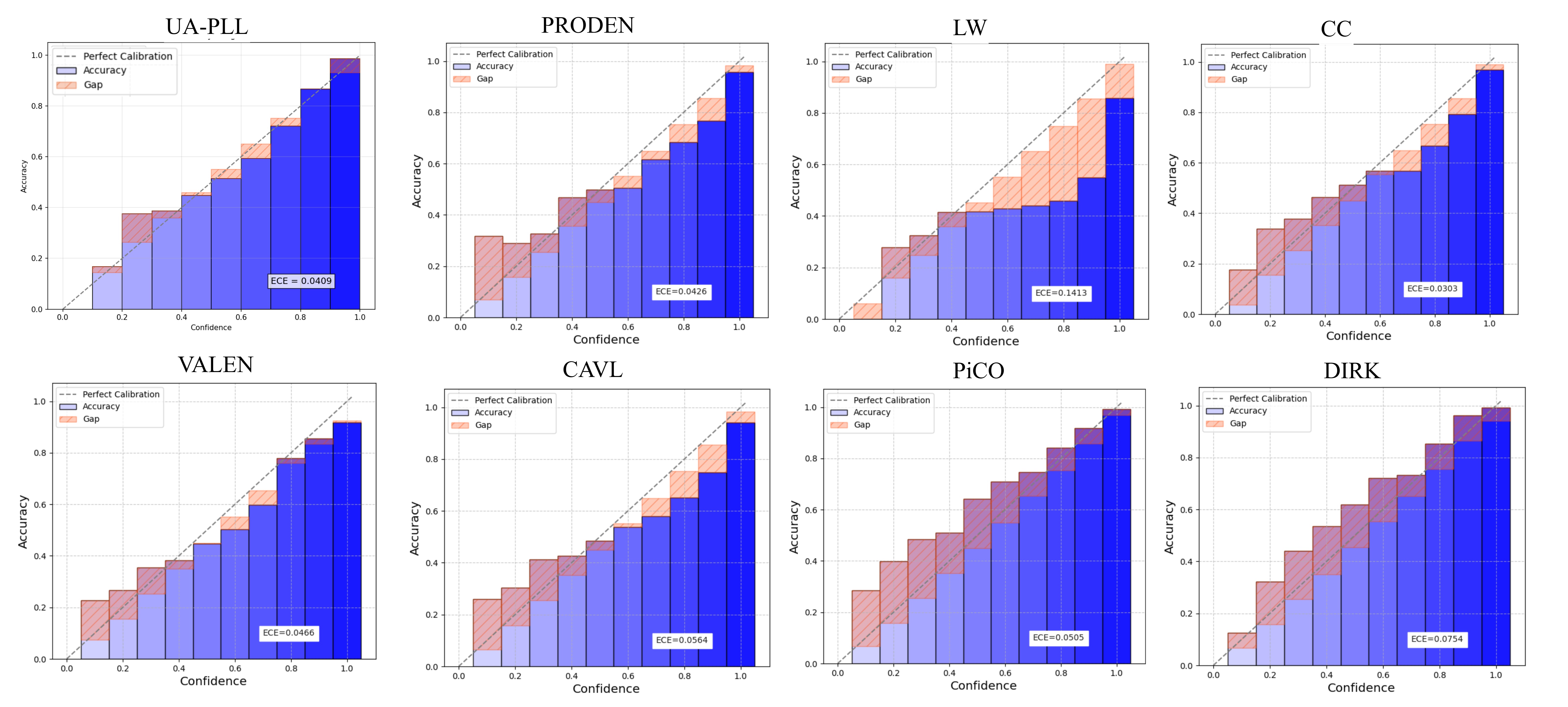}
	\caption{Reliability diagram and expected calibration error on \textbf{CIFAR-10}.}
	\label{fig4}
\end{figure}

As reported in \Cref{fig3}(a), removing the MI term (UA-PLL-w/o-${MI}$) leads to a drop in accuracy compared to the full UA-PLL model, confirming the benefit of MI estimation in uncovering latent semantic information across label classes and thereby aiding label disambiguation. Omitting the MI‑guided KNN‑based label refinement (UA-PLL-w/o-$KNN$) also degrades performance, indicating that this component effectively steers the model toward disambiguating candidate labels and assists reinforcement learning in acquiring knowledge from potential ground‑truth labels. When uncertainty‑aware action selection is removed (UA-PLL-w/o-$UA$), the model loses an effective mechanism for exploring plausible ground‑truth labels, which further reduces disambiguation quality. Meanwhile, excluding the belief evolution reward (UA-PLL-w/o-$\mathcal{R}_{1}$) will reduce the ability of the model to maintain label consistency during the disambiguation process, which is crucial for RL to maintain model robustness in exploring label disambiguation. Compared with UA-PLL-w/o-$\mathcal{R}_{2}$, the UA-PLL achieves higher disambiguation accuracy by leveraging belief gain and conflict penalty. This improvement suggests that evidential beliefs help regulate the reliability of reward signals, guiding the model to gradually focus predictions on the candidate set, thereby achieving stable and robust learning under ambiguous supervision. 
 Furthermore, the performance gaps between UA-PLL and the two reward‑ablation variants (UA-PLL-w/o-$\mathcal{R}_{1}$ and UA-PLL-w/o-$\mathcal{R}_{2}$) relative to UA-PLL-w/o-$\mathcal{R}$ jointly demonstrate the soundness of designing both the belief evolution reward and the preference‑aware evidential reward. In summary, the ablation study clearly shows that the UA-PLL outperforms all six variants, confirming that each constituent component contributes positively to the overall disambiguation capability.

\subsubsection{Analysis of Disambiguation Uncertainty}


To provide a more intuitive understanding of disambiguation uncertainty, we use the $\textbf{CIFAR-10}$ dataset with a noise rate of ($q=0.3$) as an illustrative example. As shown in \Cref{fig2}, \Cref{fig2}(a) presents the risk–coverage curves, where rejecting predictions with high uncertainty consistently leads to a reduction in risk. To further assess the quality of uncertainty estimation, we visualize the distributions of low‑uncertainty, high‑uncertainty, and falsely disambiguated predictions on the same dataset. The results are displayed in \Cref{fig2}(b) and \Cref{fig2}(c). It is evident that the distribution patterns of low‑uncertainty and high‑uncertainty samples differ markedly. Moreover, when we compare the predictions of falsely disambiguated samples with those of high‑uncertainty samples, their distribution trends are very similar. This finding further confirms the effectiveness of our proposed algorithm in uncertainty estimation, and demonstrates that high uncertainty can reliably flag false disambiguation instances.

\subsubsection{Convergence Analysis}


To empirically investigate the convergence behavior of UA-PLL, we analyze its convergence curves on four benchmark datasets, namely \textbf{CIFAR-10}, \textbf{MNIST}, \textbf{Fashion-MNIST} and \textbf{K-MNIST}, under a noise rate of \(q=0.3\). As illustrated in \Cref{fig2}(d), UA-PLL exhibits a consistent convergence trend across different datasets and gradually approaches a stable value as the learning iterations progress. This observation indicates that the proposed uncertainty-aware reward mechanism provides effective guidance for policy optimization, enabling the agent to progressively refine ambiguous labels while maintaining stable learning dynamics. In particular, the gradual stabilization of the convergence curves suggests that the disambiguation strategy can effectively adapt its decisions based on the evolving predictive distributions, thereby reducing fluctuations during the iterative optimization process. Furthermore, the consistent convergence behavior across datasets with different characteristics demonstrates the robustness of UA-PLL to variations in data distributions and label ambiguity. Overall, these empirical results indicate that UA-PLL not only achieves favorable disambiguation performance but also maintains stable optimization behavior throughout the training process, supporting its effectiveness and reliability in partial label learning.


%

\subsubsection{Visualization of MI estimation in UA-PLL}

To more intuitively demonstrate the advantages of UA-PLL, we take the \textbf{K-MNIST} dataset as an example and visualize its learned representations via clustering. As shown in the t-SNE visualization in \Cref{fig3}(b), by maximizing MI for representation learning, UA-PLL yields feature representations with significantly clearer classification boundaries compared to the initial features, resulting in a more distinct and superior clustering effect. MI estimation also causes representations of samples sharing the same label to gradually converge, while those from different classes move apart. This mechanism enables cluster centers to accurately characterize distinct label classes and effectively measure label similarity. Consequently, instance-level similarity can be leveraged to detect ambiguous labels and achieve effective disambiguation. UA-PLL thus achieves label refinement under the guidance of mutual information. Finally, the confusion matrix can further visualize the disambiguation results of UA-PLL, which also proves the effectiveness of UA-PLL disambiguation.

\begin{figure}[t] 
	\centering
	\includegraphics[width=0.48\textwidth]{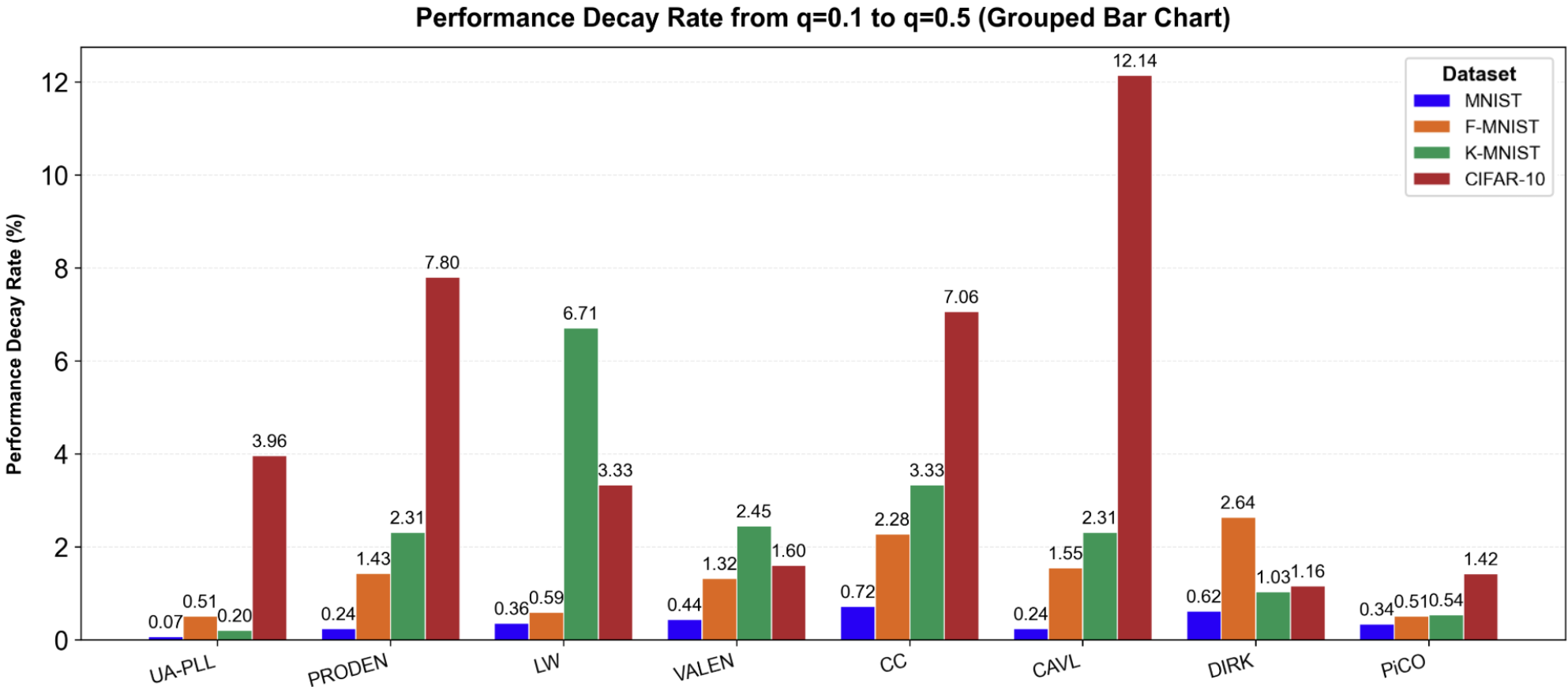}
	\caption{Performance attenuation rate of the model after increasing ambiguity.}
	\label{fig6}
\end{figure}

\subsubsection{Uncertainty Quantification of UA-PLL}

\begin{figure*}[h] 
	\centering
	\includegraphics[scale=0.13]{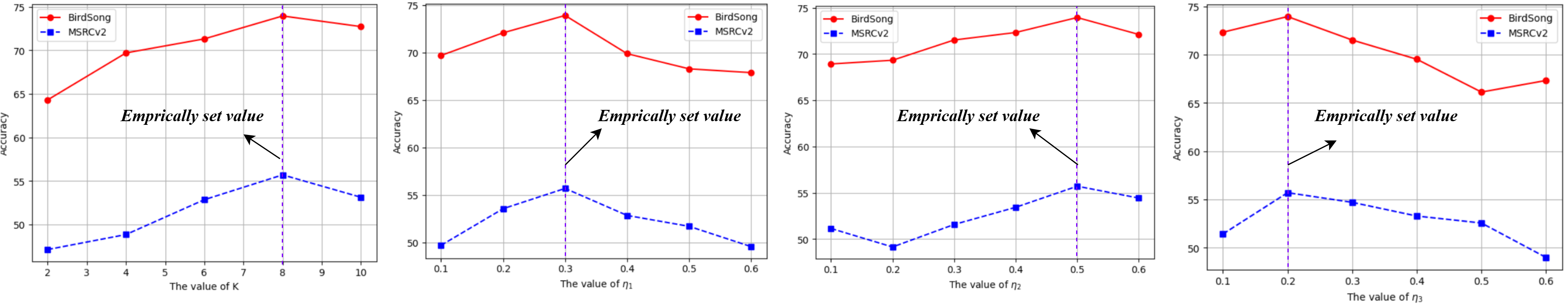}
	\caption{Parameter sensitivity analysis of UA-PLL.}
	\label{fig11}
\end{figure*}

 Existing machine learning algorithms not only require high accuracy, but also must reflect the effectiveness and reliability of the model \cite{guo2017calibration}. In \Cref{fig4}, we analyze the output uncertainty of various PLL methods. The results show that UA-PLL substantially mitigates the negative effects of label ambiguity while enhancing model robustness and reliability. Consequently, UA-PLL produces more trustworthy outputs and attains competitive \emph{expected calibration error} (ECE) scores. These findings indicate that UA-PLL enables the agent to learn optimal disambiguation behaviors through trial and error, guided by uncertainty-aware rewards. Furthermore, leveraging MI estimation to steer candidate label disambiguation not only reduces the impact of ambiguous labels but also strengthens model robustness and reliability, leading to improved output credibility and favorable ECE performance. It is worth noting that on the \textbf{CIFAR-10} dataset, UA-PLL achieves the lowest ECE among most compared algorithms, highlighting its superior reliability. Moreover, the ECE of UA-PLL is comparable to that of CC, UA-PLL consistently outperforms CC in terms of disambiguation accuracy. This demonstrates that UA-PLL not only excels in resolving label ambiguity but also maintains a satisfactory level of reliability, effectively avoiding the accumulation of errors during the disambiguation process.

\subsubsection{Computational complexity}


For each training iteration, let \(D\) the feature dimension, and \(L_e\), \(L_a\), \(L_c\) the computational costs of the backbone network, actor, and critic networks, respectively. For the backbone network, actor, and critic networks, the base cost are  \(\mathcal{O}(L_e N)\), \(\mathcal{O}(L_a N)\) and \(\mathcal{O}(L_c N)\). For the KNN-based label refinement, computing pairwise cosine similarities \(\mathcal{O}(N^2 D)\), selecting top-\(K\) neighbors \(\mathcal{O}(B^2 \log K)\), and aggregating soft labels \(\mathcal{O}(N K Q)\). For MI estimation, the time complexity is $\mathcal{O}(Nd\cdot logN)$. Therefore, the per-epoch computational complexity of the UA-PLL algorithm can reach $\mathcal{O}\bigl(N^2 D + (L_e + L_a + L_c)N + N K Q + Nd\cdot logN\bigr)$.

\subsubsection{Analysis of Error Accumulation}

To evaluate the robustness of each algorithm against the ambiguity of candidate label sets (i.e. noise ratio $q$), we analyzed the trend of classification accuracy as $q$ increased from 0.1 to 0.5, using the attenuation rate defined as $ 100\% \times(Acc (q=0.1) - Acc (q=0.5))/Acc (q=0.1)$. A smaller attenuation rate indicates a smoother performance decline under increasing ambiguity, reflecting stronger stability. As shown in \Cref{fig6}, UA-PLL exhibits the best stability throughout the increase of ambiguity, characterized by a gradual accuracy decrease and consistently low standard deviation. This makes it particularly suitable for practical scenarios where the noise ratio may change dynamically. Furthermore, combined with the reliability analysis in \Cref{fig4}, the robustness of UA-PLL against label noise is further corroborated. The random label exploration guided by uncertainty-aware reward effectively mitigates the impact of error accumulation. Additionally, as demonstrated in \Cref{fig5}, the uncertainty analysis enables effective detection of difficult instances and those suffering from erroneous disambiguation, thereby avoiding the adverse effects of mislabeled selections.

\subsubsection{Parameter sensitivity analysis}

The UA-PLL involves main parameters. i.e. $k$, $\eta_{1}=0.3$, $\eta_{2}=0.5$ and $\eta_{3}=0.2$. \Cref{fig11} illustrates the performance of UA-PLL under various parameter configurations. For clarity, results are shown only on the \textbf{BirdSong} and \textbf{MSRCv2} datasets. In these tests, one parameter is changed at a time, while the other parameters are fixed at their default values. As shown in \Cref{fig11}, UA-PLL achieves optimal performance at $k=8$, $\eta_{1}=0.3$, $\eta_{2}=0.5$ and $\eta_{3}=0.2$. These results further demonstrate the effectiveness of the UA-PLL algorithm among its various components.


\section{Conclusion} \label{section_5}

In this paper, we proposed a novel \emph{uncertainty-aware reward modeling for partial label disambiguation} (UA-PLL). The highlight of UA-PLL is that it formulated partial label disambiguation as a sequential Markov decision process to enable dynamic correction of ambiguous labels through reinforcement learning. UA-PLL builds a Dirichlet policy network for principled uncertainty quantification via evidential deep learning, and adopts an Actor–Critic architecture with stochastic policies to adaptively select candidate labels for high-uncertainty instances and alleviate error propagation. It also designs a unified reward mechanism fusing belief evolution and preference-aware evidence, and introduces an MI-guided KNN label refinement module to exploit instance semantic correlations, boost local structural consistency and enhance noise robustness. The method is superior to the state-of-the-art methods. Experiments on both benchmark and real-world datasets demonstrate its effectiveness. This work highlights the potential of combining reinforcement learning with evidence theory guidance for addressing PLL and opens new directions for decision-theoretic weakly supervised learning.

%
\begin{acks}


This work was supported in part by the “Open Competition” Project of Xiangjiang Laboratory (Grant No. 25XJJB02); the Foundation for Outstanding Research Groups of the National Natural Science Foundation of China (Grant No. 72688201); the National Natural Science Foundation of China (Grant Nos. 62401309, 62576183, and 62401362); the China Postdoctoral Science Foundation (Grant No. 2025M771692); the Shandong Provincial Natural Science Foundation General Project (Grant No. ZR2026MS1065); and the Shandong Provincial Natural Science Foundation Youth Project (Grant No. ZR2024QF119).

\end{acks}

\bibliographystyle{ACM-Reference-Format}
\bibliography{sample-base}

\end{document}